\pdfoutput=1
\documentclass[10pt,twocolumn,letterpaper]{article}

\usepackage[pagenumbers]{cvpr}

\usepackage{graphicx}
\usepackage{amsmath,amssymb}
\usepackage{booktabs}
\usepackage{multirow}
\usepackage{pifont}
\usepackage{xcolor}
\usepackage{colortbl}
\definecolor{oursbg}{RGB}{233,240,250}
\usepackage{tikz}
\usetikzlibrary{positioning,arrows.meta,calc,fit,backgrounds}

\definecolor{cvprblue}{rgb}{0.21,0.49,0.74}
\usepackage[pagebackref,breaklinks,colorlinks,allcolors=cvprblue]{hyperref}
\usepackage[capitalize]{cleveref}
\crefname{section}{Sec.}{Secs.}
\Crefname{section}{Section}{Sections}
\Crefname{table}{Table}{Tables}
\crefname{table}{Tab.}{Tabs.}

\newcommand{\ds}{LiveCPR}
\newcommand{\method}{\textup{\textsc{Monitor}}}
\newcommand{\cmark}{\ding{51}}

\newcommand{\nRecordings}{380}
\newcommand{\hTotal}{18.1}
\newcommand{\nStreams}{534}

\newcommand{\nParticipants}{37}
\newcommand{\nHospitals}{two}
\newcommand{\nSessions}{84}
\newcommand{\nSessionsCourse}{74}
\newcommand{\nSessionsFull}{10}
\newcommand{\nSessionsPre}{27}
\newcommand{\nSessionsTrain}{26}
\newcommand{\nSessionsPost}{21}

\newcommand{\nEventsOwn}{1{,}257}

\newcommand{\nTakes}{75}
\newcommand{\nTakesCommented}{31}
\newcommand{\nTakePeople}{47}

\newcommand{\nEventsEgo}{1{,}102}

\newcommand{\nWild}{221}
\newcommand{\hWild}{2.2}
\newcommand{\nWildReal}{54}
\newcommand{\nWebCand}{2{,}466}
\newcommand{\nWebKept}{223}
\newcommand{\nWebSources}{78}

\newcommand{\supp}[1]{Supp.~#1}

\newcommand{\nItems}{30}

\newcommand{\nItemsAHALay}{19}
\newcommand{\nPhases}{15}
\newcommand{\nActions}{20}

\newcommand{\stepLen}{2}
\newcommand{\winLen}{4}

\newcommand{\nCorrTrain}{81}
\newcommand{\nCorrAll}{119}

\newcommand{\nEventsAll}{2{,}823}
\newcommand{\nEventsWild}{464}

\newcommand{\nHospitalStreams}{163}
\newcommand{\hHospitalStreams}{12.4}
\newcommand{\hEgoStreams}{3.5}

\newcommand{\respWin}{10}
\newcommand{\respMed}{5.3}

\newcommand{\selfMed}{5.8}

\newcommand{\nWildMulti}{143}
\newcommand{\nRuns}{393}
\newcommand{\nRunsOut}{302}
\newcommand{\medRate}{129}

\newcommand{\pctToldFixed}{76}
\newcommand{\pctUntoldFixed}{23}
\newcommand{\nEpisodes}{871}
\newcommand{\nStreamsEval}{380}
\newcommand{\nItemsScored}{15}
\newcommand{\nEpisodesTrain}{127}
\newcommand{\rateErr}{3.5}
\newcommand{\rateAUC}{0.86}

\newcommand{\nCardsVerified}{420}

\title{\ds: A Benchmark and a Runtime Verifier for Time-Critical Proactive Mistake Correction}

\author{
Di Wen$^{1,*}$ \quad Jia Fu$^{2,*}$ \quad Sike Xiang$^{3,*}$ \quad Wenhao Guo$^{4}$ \quad Junwei Zheng$^{1}$\\[2pt]
Yufan Chen$^{1}$ \quad Ruiping Liu$^{1}$ \quad Chengzhi Wu$^{1}$ \quad Fei Teng$^{5}$ \quad Ziwen Qu$^{6}$\\[2pt]
Rijun Liao$^{7}$ \quad Amir Atapour-Abarghouei$^{3}$ \quad Danda Pani Paudel$^{8}$ \quad Kailun Yang$^{5}$ \quad Kunyu Peng$^{1,\dagger}$\\[6pt]
{\normalsize $^{1}$Karlsruhe Institute of Technology \quad $^{2}$KTH Royal Institute of Technology \quad $^{3}$Durham University}\\[1pt]
{\normalsize $^{4}$Independent Researcher \quad $^{5}$Hunan University \quad $^{6}$Chongqing Medical University}\\[1pt]
{\normalsize $^{7}$Guangdong Medical University \quad $^{8}$INSAIT, Sofia University}\\[3pt]
{\small $^{*}$Equal contribution \quad $^{\dagger}$Corresponding author}\\[1pt]
{\tt\small di.wen@kit.edu, kunyu.peng@kit.edu}
}

\begin{document}
\twocolumn[{%
\renewcommand\twocolumn[1][]{#1}%
\maketitle
\begin{center}
\centering
\includegraphics[width=\textwidth]{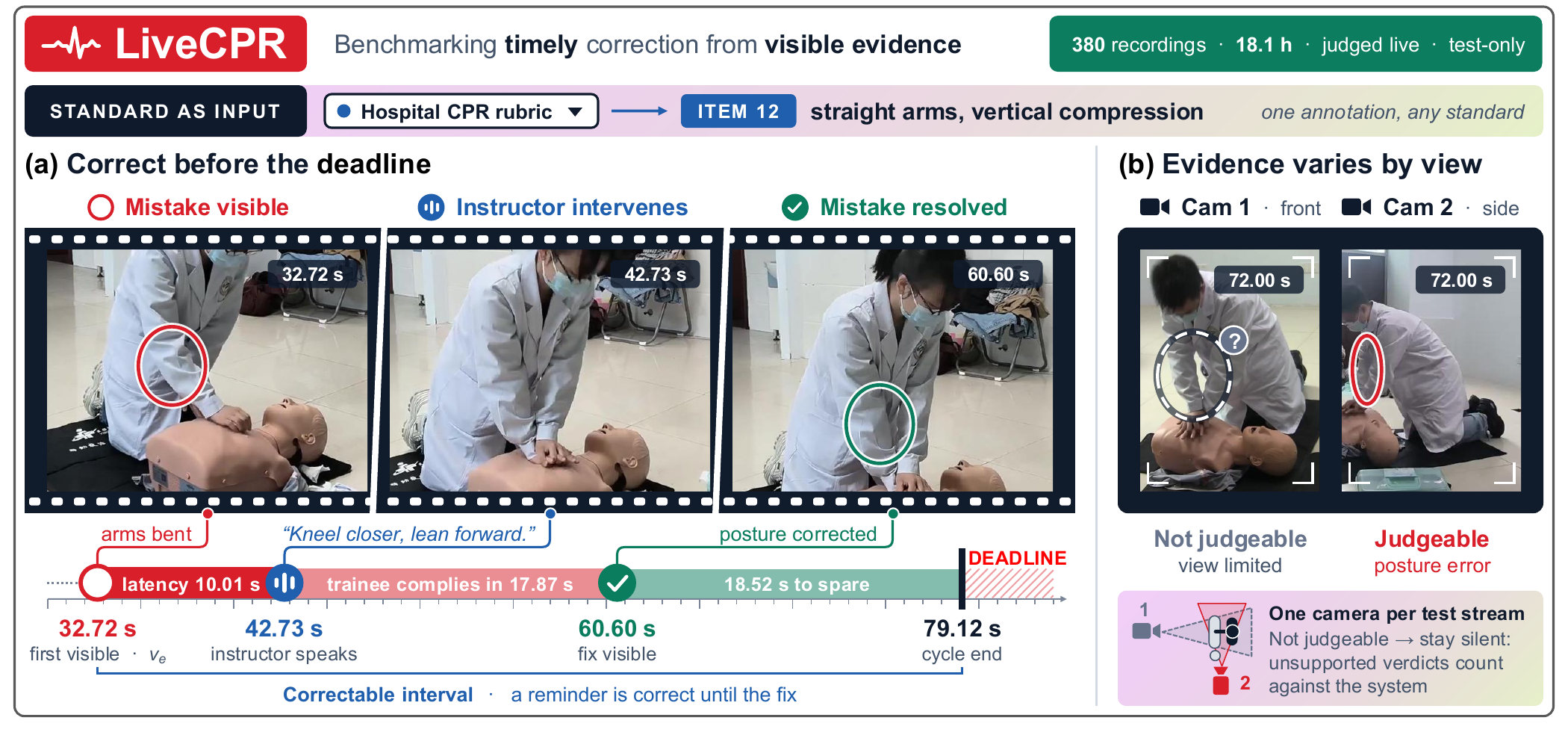}
\vspace{-5mm}
\captionof{figure}{\textbf{A reminder is warranted while the mistake is open.}
\textbf{(a)} A posture mistake is open from its first visible frame until the fix.
\textbf{(b)} In another session, this item is visible only from camera~2, so a reminder on camera~1 is unwarranted. All marks are annotations.}
\label{fig:teaser}
\end{center}
\vspace{1mm}

}]

\begin{abstract}
Survival after cardiac arrest depends, in part, on how well cardiopulmonary resuscitation (CPR) is performed, so rescuers are trained by instructors who correct their mistakes on the spot.
Video-language models increasingly speak unprompted and could take this role, yet no benchmark measures whether a reminder they give is warranted.
We present \ds, a benchmark for proactive mistake correction in CPR, where guidelines specify what is correct, how critical each step is, and how long a deviation remains correctable.
It counts a reminder as correct only while the mistake it names is visible, unfixed, and still correctable.
We record 12.4 hours of video in hospital courses (84 sessions, 37 rescuers, with live corrections and score sheets) and annotate them under one rubric together with Ego-Exo4D and public videos that include real emergencies.
On \ds, twelve multimodal large language models (MLLMs) reach a precision of at most 4.9\%, and ten streaming video LLMs detect at most 11\% of the mistakes.
We further introduce \method, a training-free runtime verifier that decides when to speak by verifying the rubric online.
It compiles each rubric item into a temporal-logic program with its own timing, runs it online over measured motion and the answers of a frozen MLLM, and names the most critical violation first.
\method\ achieves the best precision, recall, and average precision on \ds.
It triples the median precision of the MLLMs it queries, doubles their recall on critical mistakes, and raises the precision and recall of all ten streaming models.
Timely correction nonetheless remains an open challenge, since seven in ten critical mistakes still go undetected at the median; \ds\ makes progress measurable.
The hospital recordings, all annotations, and code are publicly available at \url{https://github.com/Kratos-Wen/LiveCPR}.
\end{abstract}

\section{Introduction}
\label{sec:intro}

When a heart stops, survival depends a lot on the quality of cardiopulmonary resuscitation (CPR) in the next minutes, in particular on the rate and depth of chest compressions and how briefly they are paused~\cite{christenson2009,cheskes2011,meaney2013}.
This is why CPR is taught by instructors who watch the rescuer and correct mistakes on the spot.
Corrections are taken care of, but an instructor cannot voice every mistake as it occurs.
In our hospital courses, 87\% of the critical mistakes that the instructor pointed out were fixed, compared to 32\% of the others, but three in four critical mistakes were never pointed out.
In a real emergency, the rescuer has no instructor at all.
Video-language models are now built to speak proactively, with streaming video LLMs deciding in every frame whether to respond~\cite{videollmonline,mmduet,dispider,livecc,onestreamer,streamo,thinkstream,proactvl,livestar,proassist,mmduet2}.
Such a model could take the instructor's role, yet whether the reminders it gives are warranted has not been measured.

We study \emph{proactive mistake correction} in CPR, where a system must, at every moment of resuscitation, remain silent or name the correction that is due.
A reminder helps only while the mistake it names is \emph{open}, that is, visible in the stream, not yet fixed, and still correctable.
At any other time, it distracts the rescuer, and repeated reminders are ignored~\cite{cvach2012}.
The CPR guidelines make this decidable~\cite{aha2025part7,aha2025bls,ilcor2025}, since they state which steps must occur, in which order, and within how many seconds, with numeric targets for rate, depth, and pauses, and grade how strongly each step is recommended.
Benchmarks for procedural mistake detection ask whether a model recognizes that something went wrong~\cite{assembly101,captaincook4d,egoper,impact}; benchmarks for proactive assistance ask whether a response falls within a window around a human's utterance~\cite{holoassist,qevd,proassist,egomcbench,qic,guideme}; and assessments of resuscitation classify trimmed clips or grade a whole performance~\cite{cprcoach,cpreval,simingbench}.
None of them checks whether the mistake is still visible, unfixed, and correctable when a model speaks.

We present \ds\ (\cref{fig:teaser}), a benchmark that scores this decision.
We record 37 rescuers in 84 sessions of CPR courses in two hospitals, 12.4 hours of video from two cameras, and annotate these recordings together with the CPR takes of Ego-Exo4D~\cite{egoexo4d} and public videos that include real emergencies, for 380 recordings and 18.1 hours of video in total. The judgments of instructors and physicians, whether spoken live, recorded while watching the video, or entered on the score sheet of clinical CPR training, are time-aligned with the recordings, and each recording is reviewed in full against one rubric of 30 items.

On \ds, current models fall far short.
Twelve multimodal large language models (MLLMs) are correct in fewer than one in twenty of their reminders, and ten streaming video LLMs built to decide when to speak detect at most 11\% of the scored mistakes.
We therefore introduce \method, a training-free runtime verifier that takes the decision out of the model.
It executes the rubric as temporal-logic programs over the rescuer's measured motion and a frozen MLLM's answers, so that the model perceives and the standard decides.
\method\ achieves the best precision, recall, and average precision on \ds, with three times the median precision of the twelve MLLMs it queries.
Yet seven in ten critical mistakes still go undetected, so timely correction remains an open problem, which \ds\ makes measurable.

In summary, we make three contributions.
\begin{itemize}
\item We formulate proactive mistake correction in CPR, with a definition of when a reminder is warranted and a protocol that scores it according to a standard given at the test time.
\item We introduce \ds, to our knowledge the first benchmark for procedural mistakes whose labels state when each mistake becomes visible in each camera and until it can be corrected, with 380 recordings from training rooms to real emergencies, grounded in the spoken corrections of instructors and physicians.
\item We propose \method, a training-free runtime verifier that decides when to speak by verifying the rubric online, and evaluate twenty-two systems to show what it gains and what remains unsolved.
\end{itemize}

\section{Related work}
\label{sec:related}

\paragraph{Procedural mistakes and proactive assistance.}
Procedural video understanding has moved from recognizing the steps of a task~\cite{breakfast,egoprocel,ego4d} to detecting executions that deviate from it, in datasets of recorded or scripted mistakes~\cite{assembly101,ikeaasm,holoassist,captaincook4d,egoper,industreal,impact,egoooops,piev} and, recently, online~\cite{prego,tiprego,provia,estanet}.
Methods have followed the labels available, from detectors trained on recorded mistakes or on correct executions only~\cite{captaincook4d,mistsense,egoper,amnar,gazemistake} to vision-language models prompted with the procedure~\cite{zeprom,storks2025}.
A second line asks models to intervene while the video runs.
Benchmarks record the feedback of an instructor or coach and count a response as timely within a window around the human's utterance~\cite{holoassist,qevd,proassist,egomcbench,qic,guideme}, and streaming video LLMs learn to decide at every frame whether to respond~\cite{videollmonline,mmduet,dispider,livecc,onestreamer,streamo,thinkstream,proactvl,livestar,mmduet2} and are scored on whether they answer once the evidence appears~\cite{ovobench}.
Across both lines, a mistake is labeled once per recording, all mistakes count equally, and timeliness means agreement with humans; neither annotates whether a mistake is visible, unfixed, and correctable, which decides if speaking helps.

\paragraph{Assessment of resuscitation and verification from video.}
The quality of resuscitation has been measured by sensors~\cite{meaney2013} and, from video, by estimating the compression rate~\cite{engan2016,meinichbache2018}, classifying trimmed clips of compressions~\cite{cprcoach,cpreval}, counting repetitions~\cite{repnet,transrac,livecount}, and grading a whole performance afterwards~\cite{egoems,simingbench,egoexo4d}.
Coaching from video gives feedback on how a skill was executed~\cite{expertaf,egoexofitness}, and, closest to our work, SiMing-Bench~\cite{simingbench} has MLLMs complete an expert rubric offline.
These works assess a performance; none decides, while the rescuer is at work, whether a correction is due.
Deciding against a written standard is the subject of runtime verification~\cite{leucker2009,havelund2002}, and recent work grounds its predicates in vision-language models, either offline or with learned monitors~\cite{nsvstl,hoxha2026,sentinel}.
\method\ joins assessment and runtime verification.
Its specification is a medical score sheet, evaluated online over a frozen MLLM's answers with ignorance modeled explicitly~\cite{shafer1976}, and its verdict decides when to speak.

\section{Proactive mistake correction}
\label{sec:benchmark}

\subsection{Task}
\label{sec:setting}
The task asks a system to do what an instructor does, namely to speak while a mistake can still be fixed and to stay silent otherwise.
A test instance is a stream, camera~1 of one recording observed online, together with a time-stamped transcript of the rescuer's speech.
The \emph{standard} $\mathcal{S}$, the set of rubric items to enforce, is part of the input.
Each item has a definition, a \emph{severity} (critical, important, or formal, which is not scored), a \emph{scope} (a deadline, a persistent property of ongoing compressions, or a discrete event), and a \emph{correctable interval}; items are grouped into the corrective actions $\mathcal{A}_{\mathcal{S}}$ that an instructor voices.
At every time step of \stepLen\,s, the system scores every action and either stays silent or issues one reminder that names an action $a\in\mathcal{A}_{\mathcal{S}}$.
An action is \emph{raised} while its score exceeds the system's threshold; a decision taken at time $t$ is scored at $t+\delta$, where $\delta$ is the system's measured latency.
The time step covers the median decision latency of all measured systems but one (\supp{E}), so that every system is evaluated in real time.
No system is trained on the recordings of \ds, which is test-only.

\subsection{When a reminder is warranted}
\label{sec:primary}
\label{sec:dar}
A mistake $e$ of action $a_e$ is \emph{open} during $I_e=[v_e,c_e]$, from the time $v_e$ at which it becomes visible in the stream until $c_e$, when the rescuer has fixed it or, at the latest, when its correctable interval ends.
The correctable interval ends with the cycle of compressions for a compression mistake, when compressions resume for a pause, with the shock for a mistake in preparing the defibrillator, and with the step under way at or after $v_e$ for any other mistake.

A reminder of action $a$ at time $t$ is \emph{correct} if a mistake of $a$ is open at $t$, and \emph{false} otherwise; silence is correct whenever no mistake is open.
Every recording is reviewed in full against the rubric (\cref{sec:annotation}), so an action without an open mistake counts as performed correctly, and a reminder about a mistake that the camera cannot show at that moment counts as false.

After a reminder, a system stays silent for a response window $W=\respWin$\,s.
This is the delay the guidelines tolerate for the pulse check~\cite{aha2025part7} and for the pause between two cycles of compressions~\cite{aha2025bls}.
It is also close to human response times, since rescuers in our hospital courses complied with a spoken correction within \respMed\,s at the median and fixed a mistake unprompted within \selfMed\,s.
Once the window has passed, the system names the highest-scored raised action not yet named since that action was raised.

\subsection{Metrics}
\label{sec:metrics}
The primary measures are \emph{recall} and \emph{precision} under the system's own decision rule.
Recall is the fraction of mistakes that receive a correct reminder within $I_e$.
It is reported for each severity tier, critical and important (\cref{sec:rubric}), and over all mistakes, and the tiers are read together because the order in which a system speaks can raise one at the expense of the other.
Precision is the fraction of reminders that are correct, reported with the reminders per minute.
Both are standard measures of detection; \ds\ changes only when a reminder counts as correct, inside a mistake's open interval rather than near a human utterance~\cite{qevd,proassist}.
The \emph{average precision} (AP) of a tier complements them.
It is the area under the precision--recall curve traced by thresholding the scores of that tier and measures how well the scores rank the open mistakes, independently of the decision rule.

The compression rate is a continuous quantity that cannot be judged reliably by eye~\cite{brennan2016} and for which the guidelines consider feedback devices reasonable~\cite{aha2025part7}.
It is therefore scored in a separate channel rather than among the mistakes above.
A compression run is an uninterrupted sequence of counted strokes; the highest score that a system gives the rate action during a run should flag whether the run lies outside 100--120 per minute~\cite{aha2025part7}, and the channel reports the area under the ROC curve (AUROC) over all runs.
The AUROCs of \cref{sec:sees} diagnose perception.

\section{Data and annotation}
\label{sec:dataset}

\begin{figure*}[t]
\centering
\includegraphics[width=\textwidth]{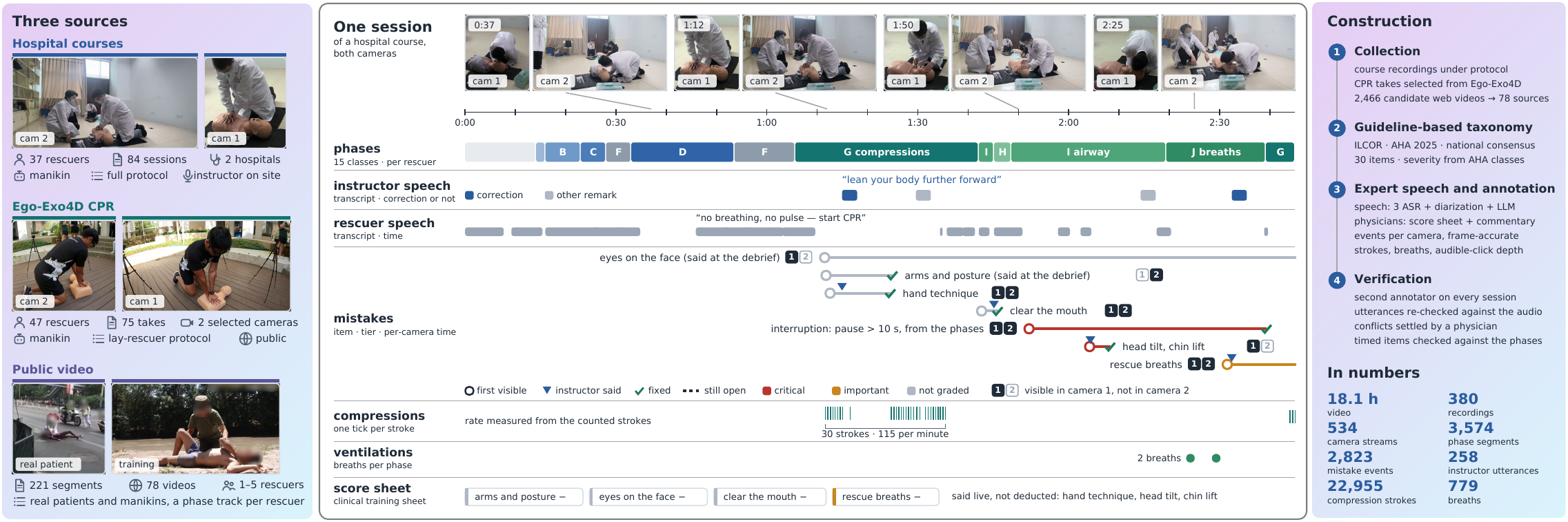}
\caption{The three sources of \ds\ (left), one hospital session with both cameras, action phases, speech, mistakes timed per camera, corrections and fixes, counted strokes and breaths, and the examiner's deductions (middle), and construction and totals (right).}
\label{fig:overview}
\vspace{-0.0082\textwidth}%
\end{figure*}

Scoring this task requires four labels that no dataset of procedural mistakes provides together.
The labels record when each mistake becomes visible in each camera, until when it can be corrected, whether and when the rescuer fixed it, and, from a completed score sheet for every recording, where no mistake occurred.
\ds\ provides all four (\cref{fig:overview}) for \nEventsAll\ mistake events in \nRecordings\ recordings from three sources.

\subsection{Data collection}
\label{sec:sources}

\paragraph{Hospital courses.}
At \nHospitals\ hospitals, two synchronized cameras on opposite sides of the scene (a single camera in five sessions) recorded \nParticipants\ rescuers working on an adult manikin with a training defibrillator.
The cameras, handheld or on tripods, change position from session to session, and background and lighting differ between scenes.
The \hHospitalStreams\ hours of video comprise \nSessionsCourse\ sessions before, during, and after a CPR course (\nSessionsPre, \nSessionsTrain, and \nSessionsPost) and \nSessionsFull\ complete executions following the Chinese public course~\cite{cn2016}.
During the course, the instructor corrected the rescuer aloud while the rescuer worked; before and after it, examiners scored every item on the score sheet that the hospitals use in clinical CPR training.

\paragraph{Ego-Exo4D CPR.}
Ego-Exo4D~\cite{egoexo4d} contains \nTakes\ CPR takes in which \nTakePeople\ participants follow a lay-rescuer protocol on a manikin (\hEgoStreams\ hours of video); we use two exocentric views of each take and the released transcripts.

\paragraph{Public video.}
Searches of video platforms and news sites returned \nWebCand\ candidate CPR videos, of which \nWebKept\ were retained after screening.
From these, annotators cut \nWild\ segments from \nWebSources\ source videos under fixed inclusion criteria, which require an adult receiving CPR, filmed from a third-person view with the rescuer's trunk, arms, and hand--chest contact visible (\hWild\ hours of video).
They cover real emergencies (\nWildReal\ segments), drills, demonstrations, and staged scenes, with the occlusion, camera motion, bystanders, and rescuer teams that training rooms lack.
In \nWildMulti\ segments, two or more rescuers act, each with an action-phase track~\cite{ravar,hopadiff}.

\subsection{Expert judgment}
\label{sec:experts}
Three kinds of expert judgment enter \ds, namely corrections spoken live by the instructor or an examiner, deductions on the score sheet, and the spoken commentary of physicians.
Physicians comment while watching a recording in a tool built for \ds\ that plays both cameras and records them correcting the rescuer as in live teaching; for \nTakesCommented\ Ego-Exo4D takes, we use the expert commentary released with the dataset.
Three speech recognizers~\cite{whisper,qwen3asr,paraformer} and a diarization model~\cite{pyannote} that identifies the instructor across sessions transcribe all speech in the courses, and Whisper~\cite{whisper} transcribes the physicians' commentary.
A language model~\cite{qwen3} then corrects the medical terms and labels every expert utterance with its purpose (correction, instruction, confirmation, or explanation), the rubric item, and the mistake it names.
These labels are only proposals.
An annotator judges each utterance against the video, a second annotator re-checks it and aligns it with the audio, and the corrections become mistake events (\supp{A}).

\subsection{Annotation}
\label{sec:annotation}

\paragraph{Mistake events and score sheets.}
Annotators watch every recording in full against the rubric and the guidelines (\supp{D}) and add every visible mistake that no expert named.
Each mistake event records the rubric item, its provenance, the earliest time at which the mistake becomes visible in each camera, and, where an expert named it, the time and words of the correction.
Every recording also receives a completed score sheet that marks each item as correct, wrong, or not judgeable, so that an action without an event counts as performed correctly; a second annotator reviews every event, and a physician adjudicates disagreements.

\paragraph{Outcomes and observability.}
For every mistake in the hospital and public recordings, annotators record whether and when the rescuer fixed it; a mistake in Ego-Exo4D stays open until the procedure closes it.
Each camera is annotated in isolation and without the instructor's speech.
Observability is fixed per camera over a mistake's correctable interval, items a camera cannot judge are marked with their time spans, and occluded compression items count as unobservable.

\paragraph{Action phases, strokes, and depth.}
Every recording is segmented frame-wise into \nPhases\ action phases of the rescuer and a background class.
Within compression and ventilation phases, the strokes and breaths are counted, so the rate of every compression run, an uninterrupted sequence of strokes, is measured rather than judged.
Pauses of more than 10\,s outside rhythm analysis and shock~\cite{aha2025part7,aha2025bls}, and late resumptions after a shock, are labeled from the phases of all rescuers (\supp{E}).
The rate is evaluated on the \nCardsVerified\ compression segments whose strokes an annotator counted or reviewed.
Depth is labeled stroke by stroke where the manikin's click is audible.

\subsection{Rubric}
\label{sec:rubric}
This clinical score sheet lists \nItems\ items, each matched against the 2025 checklists of the American Heart Association (AHA) for providers and lay rescuers~\cite{aha2025bls,aha2025hs}, the 2016 Chinese expert consensus~\cite{cn2016}, and the 2025 recommendations of the International Liaison Committee on Resuscitation (ILCOR)~\cite{ilcor2025} (\supp{D}).
An item's severity follows its class of recommendation in the 2025 AHA guidelines~\cite{aha2025part7}.
Class~1 (\emph{should}) is critical, class~2a (\emph{is reasonable}) is important, and an ungraded item is formal.
Each item also records the evidence that decides it and the standards that include it.
The \nItemsAHALay\ items common to the hospital score sheet, the Chinese public course, and the AHA provider and lay-rescuer courses form the \emph{consensus standard}; its \nItemsScored\ critical and important items are scored.
Items are grouped into \nActions\ corrective actions; selecting a standard changes only the items and severities, so one annotation serves every standard.
Calling for help and checking responsiveness are verbal, so the rescuer's speech enters as a transcript; no audio, which would carry the instructor's corrections, reaches a system.

\subsection{Statistics}
\label{sec:norm}
The \nEventsAll\ mistake events divide into \nEventsOwn\ in the hospital courses, \nEventsEgo\ in Ego-Exo4D, and \nEventsWild\ in public video (\cref{fig:overview}; per source in \supp{A}).
On the evaluated cameras, the events of the consensus standard form the \nEpisodes\ scored mistakes (\supp{E}), and \nRunsOut\ of the \nRuns\ compression runs lie outside 100--120 per minute (median \medRate).
In the hospital courses, \pctToldFixed\% of the mistakes that the instructor pointed out were fixed, against \pctUntoldFixed\% of the others.

\section{\method: the rubric as a runtime verifier}
\label{sec:method}
\begin{figure*}[t]
\centering
\includegraphics[width=\textwidth]{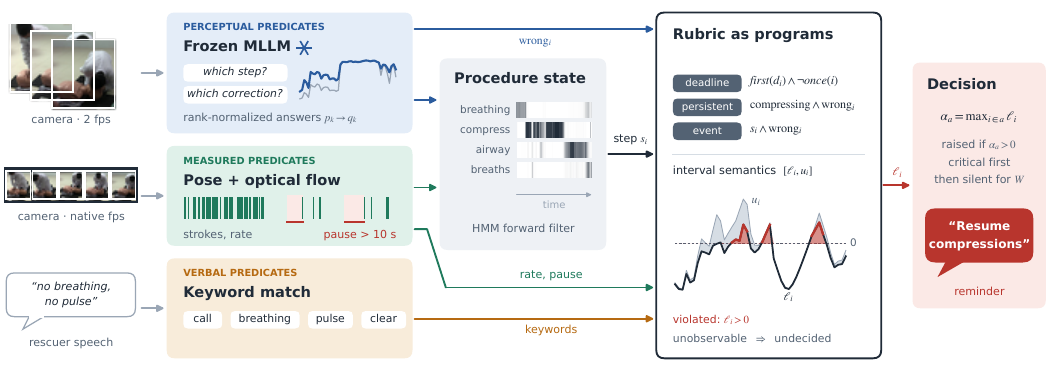}
\caption{\method. Perceptual (\cref{eq:rank}), measured, and verbal predicates feed the procedure state and the programs compiled from the rubric; a program is violated where the lower bound of its interval (\cref{eq:discount}) is positive (red), and critical mistakes are named first.}
\label{fig:method}
\end{figure*}

The rubric that defines the labels specifies what an instructor must observe, and \method\ executes it online as a runtime monitor~\cite{leucker2009} (\cref{fig:method}); nothing is trained (constants in \supp{F}).
At every time step, typed predicates and a procedure state tell what is happening; each item's past-time temporal-logic formula~\cite{havelund2002}, evaluated with interval semantics, tells whether the item is violated; and a decision rule tells whether to speak now.

\paragraph{Typed predicates.}
The formulas are built from atomic predicates of three types.
\emph{Perceptual} predicates are answered by a frozen MLLM from the recent frames of one camera.
A \emph{step query} asks which step or property holds (\eg, hands on the chest), and a \emph{correction query} asks which correction is due, read as evidence that an item is wrong; predicate $k$ receives a probability $p_k(t)$ from one forward pass~\cite{vqascore}.
\emph{Measured} predicates are read from the same camera at its native frame rate.
The optical flow~\cite{farneback2003} of the rescuer's upper body, located by a pose estimator~\cite{rtmpose}, gives the strokes, and a detector~\cite{deimv2} tells whether a person is in view; runs, pauses, and rates follow from the intervals between strokes, without a set duration.
\emph{Verbal} predicates are keyword matches in what the rescuer has said.
Model probabilities are not comparable across models or cameras, so each is replaced by its label-free rank normalization
\begin{equation}
q_k(t)=\frac{N_0\,F_0\bigl(p_k(t)\bigr)+n_t\,F_t\bigl(p_k(t)\bigr)}{N_0+n_t},
\label{eq:rank}
\end{equation}
where $F_t$ is the empirical distribution of the model's answers to all predicates over the $n_t$ time steps of this stream so far, $F_0$ that over the streams processed before, and $N_0$ B{\"u}hlmann's credibility constant~\cite{buhlmann1967}, estimated from these streams without labels.
A predicate \emph{holds} when its margin $\rho_k(t)=2q_k(t)-1$, a robustness value of quantitative temporal logic~\cite{fainekos2009}, is positive.

\paragraph{Procedure state.}
The step predicates, which indicate the step under way, are fused by a forward filter over the guideline's step order, a hidden Markov model whose emissions are the normalized step predicates and the measured compressions.
Its posterior, rather than the model's raw answer, decides when a step has begun, so a step the model sees fleetingly out of order does not trigger a deadline.

\paragraph{Interval semantics.}
Every predicate carries an interval of margins $[\ell_k(t),u_k(t)]\subseteq[-1,1]$, bounded by the support the evidence gives it and the support the evidence leaves possible.
A perceptual predicate is discounted toward total ignorance, $[-1,1]$, as in evidence theory~\cite{shafer1976}, by a weight $w_k$,
\begin{equation}
[\ell_k,u_k]=\bigl[\rho_k-w_k(1+\rho_k),\;\rho_k+w_k(1-\rho_k)\bigr],
\label{eq:discount}
\end{equation}
with $w_k=\max\{o_t,\lambda(1-|2p_k-1|)\}$, where $o_t$ is the share of the last 4\,s with no person in view; $\lambda=\tfrac12$ lies midway between taking an answer at face value and its most uncertain reading~\cite{josang2016}.
An uncertain answer thus widens the interval instead of moving it.
Verbal predicates are points, and a measured one is discounted only where the model contradicts it.
Formulas are evaluated by interval arithmetic, so an unobservable predicate leaves an item undecided rather than violated.

\paragraph{Programs.}
The three scopes of the rubric compile into three templates.
A deadline item $i$ with successor step $d_i$ is violated when $d_i$ begins before $i$ has been observed, $\mathit{first}(d_i)\wedge\neg\mathit{once}(i)$, where $\mathit{first}(\phi)$ marks the first time $\phi$ holds and $\mathit{once}(\phi)$ holds if $\phi$ has ever held; this is how omissions are labeled, and the violation stays raised for $W$.
A persistent item is violated while compressions are measured and its execution is judged wrong, $\mathrm{compressing}\wedge\mathrm{wrong}_i$; for the compression rate, the measurement replaces the judgment wherever strokes are detected.
An event item is violated while its step is under way and its execution is judged wrong, $s_i\wedge\mathrm{wrong}_i$ for its step $s_i$; where the guidelines set a time limit, the measurement decides, as for an interruption, $\mathit{once}(\mathrm{compressing})\wedge\mathrm{pause}_{>10\,\mathrm{s}}\wedge\neg(\mathrm{analysis}\vee\mathrm{shock})$.
Guideline quantities enter as constants, and the standard enters as the set of items compiled, so changing the standard changes only the items compiled.

\paragraph{Decision.}
Let $[\ell_i,u_i]$ be the interval of the violation formula of item $i$.
The score $\alpha_a(t)$ of an action is that of its most violated item, namely the lower bound $\ell_i(t)$ smoothed over time steps, plus 0.05 times the model's judgment of the item in the correction query to break ties.
An action is raised while $\alpha_a$ is positive, that is, while the evidence that remains after discounting supports the violation, so an uncertain answer alone raises no reminder, while a measurement can.
Of the actions raised when \method\ may speak, a critical one (class~1) is spoken before an important one (class~2a), and within a tier, the one with stronger evidence comes first, since the guidelines rank the classes without weighting them.
The program is identical for every model.

\section{Experiments}
\label{sec:experiments}

\begin{table*}[t]
\centering\footnotesize
\setlength{\tabcolsep}{2.6pt}
\renewcommand{\arraystretch}{0.92}
\caption{Results on \ds\ (consensus standard; \nEpisodes\ mistakes in \nStreamsEval\ streams) of each model alone (left) and as the perception of \method\ (right). Input is the camera at 2\,fps (V) and speech as text (S), or annotations for reference systems. R\textsubscript{crit}, R\textsubscript{imp}, and R denote recall on critical, important, and all mistakes, Prec.\ precision, AP\textsubscript{crit} and AP\textsubscript{imp} average precision per tier (all in \%), Rem./min reminders per minute, and AUROC\textsubscript{rate} the rate channel. Median is over the twelve MLLMs; bold marks the best non-reference result per metric.}
\label{tab:main}
\resizebox{\textwidth}{!}{%
\begin{tabular}{llcccccccc@{\hskip 10pt}cccccccc}
\toprule
 & & \multicolumn{8}{c}{Model alone} & \multicolumn{8}{c}{Model + \method\ (ours)} \\
\cmidrule(lr){3-10}\cmidrule(lr){11-18}
Model & Input & R\textsubscript{crit}$\uparrow$ & R\textsubscript{imp}$\uparrow$ & R$\uparrow$ & Prec.$\uparrow$ & AP\textsubscript{crit}$\uparrow$ & AP\textsubscript{imp}$\uparrow$ & Rem./min & AUROC\textsubscript{rate}$\uparrow$ & R\textsubscript{crit}$\uparrow$ & R\textsubscript{imp}$\uparrow$ & R$\uparrow$ & Prec.$\uparrow$ & AP\textsubscript{crit}$\uparrow$ & AP\textsubscript{imp}$\uparrow$ & Rem./min & AUROC\textsubscript{rate}$\uparrow$ \\
\midrule
\multicolumn{18}{l}{\textit{Multimodal LLMs}} \\
OneJev-4B \cite{onejev} & V+S & 11.0 & 8.9 & 10.2 & 4.6 & 1.71 & 1.96 & 3.7 & 0.46 & \cellcolor{oursbg}30.8 & \cellcolor{oursbg}23.0 & \cellcolor{oursbg}27.9 & \cellcolor{oursbg}13.5 & \cellcolor{oursbg}8.97 & \cellcolor{oursbg}2.92 & \cellcolor{oursbg}4.1 & \cellcolor{oursbg}\textbf{0.86} \\
OneJev-9B \cite{onejev} & V+S & 13.9 & 5.2 & 10.7 & 4.1 & 1.15 & 1.46 & 4.0 & 0.39 & \cellcolor{oursbg}30.3 & \cellcolor{oursbg}22.7 & \cellcolor{oursbg}27.4 & \cellcolor{oursbg}13.4 & \cellcolor{oursbg}9.82 & \cellcolor{oursbg}2.95 & \cellcolor{oursbg}4.1 & \cellcolor{oursbg}0.84 \\
OneJev-27B \cite{onejev} & V+S & 7.2 & 7.7 & 7.3 & 4.9 & 1.99 & 2.30 & 2.4 & 0.42 & \cellcolor{oursbg}31.2 & \cellcolor{oursbg}20.6 & \cellcolor{oursbg}27.2 & \cellcolor{oursbg}11.9 & \cellcolor{oursbg}7.84 & \cellcolor{oursbg}2.48 & \cellcolor{oursbg}4.5 & \cellcolor{oursbg}0.85 \\
VideoJev-4B \cite{videojev} & V+S & 6.4 & 8.0 & 7.0 & 3.5 & 2.52 & 1.27 & 3.1 & 0.44 & \cellcolor{oursbg}29.5 & \cellcolor{oursbg}20.6 & \cellcolor{oursbg}26.2 & \cellcolor{oursbg}12.4 & \cellcolor{oursbg}11.50 & \cellcolor{oursbg}2.35 & \cellcolor{oursbg}4.1 & \cellcolor{oursbg}\textbf{0.86} \\
VideoJev-35B \cite{videojev} & V+S & 13.8 & 5.5 & 10.7 & 2.9 & 2.02 & 2.40 & 5.4 & 0.41 & \cellcolor{oursbg}31.4 & \cellcolor{oursbg}13.8 & \cellcolor{oursbg}24.8 & \cellcolor{oursbg}13.0 & \cellcolor{oursbg}7.90 & \cellcolor{oursbg}2.55 & \cellcolor{oursbg}3.8 & \cellcolor{oursbg}0.85 \\
Qwen3.6-27B \cite{qwen36} & V+S & 8.4 & 3.4 & 6.5 & 4.3 & 2.33 & 2.47 & 2.3 & 0.44 & \cellcolor{oursbg}26.2 & \cellcolor{oursbg}22.4 & \cellcolor{oursbg}24.8 & \cellcolor{oursbg}9.8 & \cellcolor{oursbg}8.28 & \cellcolor{oursbg}\textbf{2.98} & \cellcolor{oursbg}4.5 & \cellcolor{oursbg}0.84 \\
Qwen3.8-27B \cite{qwen38} & V+S & 2.6 & 0.9 & 2.0 & 2.9 & 1.80 & 0.94 & 1.1 & 0.43 & \cellcolor{oursbg}31.7 & \cellcolor{oursbg}16.0 & \cellcolor{oursbg}25.8 & \cellcolor{oursbg}11.8 & \cellcolor{oursbg}9.06 & \cellcolor{oursbg}2.61 & \cellcolor{oursbg}4.4 & \cellcolor{oursbg}0.85 \\
Qwen3-VL-32B \cite{qwen3vl} & V+S & 15.0 & 14.4 & 14.8 & 4.7 & 1.57 & 2.24 & 4.6 & 0.43 & \cellcolor{oursbg}\textbf{34.9} & \cellcolor{oursbg}19.0 & \cellcolor{oursbg}\textbf{28.9} & \cellcolor{oursbg}11.8 & \cellcolor{oursbg}5.82 & \cellcolor{oursbg}2.57 & \cellcolor{oursbg}4.7 & \cellcolor{oursbg}0.85 \\
Molmo2-8B \cite{molmo2} & V+S & 17.8 & 0.6 & 11.4 & 4.5 & 1.43 & 0.34 & 4.5 & 0.50 & \cellcolor{oursbg}25.1 & \cellcolor{oursbg}11.7 & \cellcolor{oursbg}20.1 & \cellcolor{oursbg}15.2 & \cellcolor{oursbg}5.98 & \cellcolor{oursbg}2.75 & \cellcolor{oursbg}2.3 & \cellcolor{oursbg}0.72 \\
MOSS-VL-Realtime \cite{mossvl} & V+S & 17.4 & 7.1 & 13.5 & 3.9 & 2.92 & 1.47 & 5.5 & 0.43 & \cellcolor{oursbg}26.4 & \cellcolor{oursbg}16.6 & \cellcolor{oursbg}22.7 & \cellcolor{oursbg}15.4 & \cellcolor{oursbg}7.82 & \cellcolor{oursbg}2.13 & \cellcolor{oursbg}2.8 & \cellcolor{oursbg}0.85 \\
Clef-flash \cite{clef,clefomni} & V+S & 15.8 & 7.1 & 12.5 & 3.4 & 0.97 & 0.38 & 5.6 & 0.46 & \cellcolor{oursbg}25.5 & \cellcolor{oursbg}15.6 & \cellcolor{oursbg}21.8 & \cellcolor{oursbg}11.7 & \cellcolor{oursbg}5.32 & \cellcolor{oursbg}2.43 & \cellcolor{oursbg}3.4 & \cellcolor{oursbg}0.81 \\
Clef-omni \cite{clefomni} & V+S & 16.3 & 6.1 & 12.5 & 4.1 & 1.45 & 0.73 & 4.6 & 0.47 & \cellcolor{oursbg}23.1 & \cellcolor{oursbg}21.8 & \cellcolor{oursbg}22.6 & \cellcolor{oursbg}10.4 & \cellcolor{oursbg}4.71 & \cellcolor{oursbg}2.46 & \cellcolor{oursbg}4.2 & \cellcolor{oursbg}0.82 \\
\textit{Median} & & 13.9 & 6.6 & 10.7 & 4.1 & 1.76 & 1.46 & 4.2 & 0.43 & \cellcolor{oursbg}29.9 & \cellcolor{oursbg}19.8 & \cellcolor{oursbg}25.3 & \cellcolor{oursbg}12.1 & \cellcolor{oursbg}7.87 & \cellcolor{oursbg}2.56 & \cellcolor{oursbg}4.1 & \cellcolor{oursbg}0.85 \\
\midrule
\multicolumn{18}{l}{\textit{Streaming video LLMs}} \\
VideoLLM-online \cite{videollmonline} & V+S & 0.9 & 0.3 & 0.7 & 11.7 & 0.12 & 0.29 & 0.1 & 0.52 & \cellcolor{oursbg}19.4 & \cellcolor{oursbg}17.2 & \cellcolor{oursbg}18.6 & \cellcolor{oursbg}12.3 & \cellcolor{oursbg}5.40 & \cellcolor{oursbg}2.18 & \cellcolor{oursbg}2.7 & \cellcolor{oursbg}0.84 \\
MMDuet \cite{mmduet} & V & 10.1 & 3.1 & 7.5 & 2.7 & 1.17 & 0.29 & 4.3 & 0.49 & \cellcolor{oursbg}33.2 & \cellcolor{oursbg}14.1 & \cellcolor{oursbg}26.1 & \cellcolor{oursbg}13.7 & \cellcolor{oursbg}6.02 & \cellcolor{oursbg}2.06 & \cellcolor{oursbg}4.0 & \cellcolor{oursbg}0.84 \\
Dispider \cite{dispider} & V+S & 1.8 & 0.0 & 1.1 & 4.8 & 0.12 & 0.02 & 0.3 & 0.49 & \cellcolor{oursbg}25.5 & \cellcolor{oursbg}15.0 & \cellcolor{oursbg}21.6 & \cellcolor{oursbg}13.6 & \cellcolor{oursbg}6.41 & \cellcolor{oursbg}2.56 & \cellcolor{oursbg}3.0 & \cellcolor{oursbg}0.85 \\
ProAssist \cite{proassist} & V+S & 14.5 & 0.9 & 9.4 & 11.0 & 2.21 & 0.41 & 1.9 & 0.48 & \cellcolor{oursbg}27.9 & \cellcolor{oursbg}16.9 & \cellcolor{oursbg}23.8 & \cellcolor{oursbg}\textbf{16.5} & \cellcolor{oursbg}5.89 & \cellcolor{oursbg}2.22 & \cellcolor{oursbg}3.1 & \cellcolor{oursbg}0.76 \\
LiveStar \cite{livestar} & V+S & 1.7 & 0.0 & 1.0 & 1.6 & 0.04 & 0.02 & 0.9 & 0.51 & \cellcolor{oursbg}7.3 & \cellcolor{oursbg}16.9 & \cellcolor{oursbg}10.9 & \cellcolor{oursbg}6.5 & \cellcolor{oursbg}2.79 & \cellcolor{oursbg}2.34 & \cellcolor{oursbg}2.4 & \cellcolor{oursbg}0.85 \\
MMDuet2 \cite{mmduet2} & V+S & 5.9 & 1.8 & 4.4 & 3.2 & 0.34 & 0.38 & 1.9 & 0.50 & \cellcolor{oursbg}24.6 & \cellcolor{oursbg}19.3 & \cellcolor{oursbg}22.6 & \cellcolor{oursbg}11.4 & \cellcolor{oursbg}5.14 & \cellcolor{oursbg}1.92 & \cellcolor{oursbg}3.8 & \cellcolor{oursbg}0.85 \\
Streamo \cite{streamo} & V+S & 13.2 & 6.4 & 10.7 & 7.8 & 2.05 & 0.44 & 2.0 & 0.45 & \cellcolor{oursbg}24.8 & \cellcolor{oursbg}25.5 & \cellcolor{oursbg}25.0 & \cellcolor{oursbg}16.3 & \cellcolor{oursbg}11.09 & \cellcolor{oursbg}2.02 & \cellcolor{oursbg}3.0 & \cellcolor{oursbg}0.85 \\
ThinkStream \cite{thinkstream} & V+S & 8.1 & 6.7 & 7.6 & 4.7 & 0.79 & 0.50 & 3.4 & 0.47 & \cellcolor{oursbg}22.9 & \cellcolor{oursbg}18.4 & \cellcolor{oursbg}21.2 & \cellcolor{oursbg}15.1 & \cellcolor{oursbg}10.79 & \cellcolor{oursbg}1.69 & \cellcolor{oursbg}2.7 & \cellcolor{oursbg}\textbf{0.86} \\
Proact-VL \cite{proactvl} & V+S & 2.9 & 0.3 & 2.0 & 3.3 & 0.15 & 0.06 & 0.9 & 0.50 & \cellcolor{oursbg}28.1 & \cellcolor{oursbg}\textbf{28.5} & \cellcolor{oursbg}28.2 & \cellcolor{oursbg}11.9 & \cellcolor{oursbg}\textbf{12.29} & \cellcolor{oursbg}2.35 & \cellcolor{oursbg}4.2 & \cellcolor{oursbg}0.85 \\
OneStreamer \cite{onestreamer} & V+S & 2.2 & 0.9 & 1.7 & 2.3 & 0.08 & 0.23 & 1.0 & 0.52 & \cellcolor{oursbg}32.1 & \cellcolor{oursbg}19.3 & \cellcolor{oursbg}27.3 & \cellcolor{oursbg}13.0 & \cellcolor{oursbg}11.44 & \cellcolor{oursbg}2.21 & \cellcolor{oursbg}3.8 & \cellcolor{oursbg}0.83 \\
\midrule
\multicolumn{18}{l}{\textit{Reference systems}} \\
Random reminders & -- & 14.3 & 7.4 & 11.7 & 4.3 & 1.16 & 0.68 & 4.2 & -- & -- & -- & -- & -- & -- & -- & -- & -- \\
Phase prior & phases & 14.1 & 14.4 & 14.2 & 5.1 & 2.02 & 1.46 & 3.9 & 0.51 & -- & -- & -- & -- & -- & -- & -- & -- \\
Oracle & mistakes & 85.5 & 87.4 & 86.2 & 100.0 & 85.50 & 87.42 & 1.2 & -- & -- & -- & -- & -- & -- & -- & -- & -- \\
\bottomrule
\end{tabular}}
\end{table*}

\paragraph{Setup.}
Every model receives the video of one camera at 2 frames per second (fps) and the rescuer's speech as text.
The twelve \emph{MLLMs} are frozen. \emph{Alone}, a model answers the correction query at every time step over the last \winLen\,s, with the \nActions\ corrective actions and \emph{nothing is wrong} as options, and issues a reminder when an action of the standard has positive log-odds against silence.
\method\ takes these answers and those to the step query as perceptual predicates and adds two measurements at the camera's native frame rate, the rescuer's motion and whether a person is in view.
The ten \emph{streaming video LLMs}~\cite{videollmonline,mmduet,dispider,onestreamer,streamo,thinkstream,proactvl,livestar,proassist,mmduet2} run in the configuration of their official code and issue a reminder when their own trigger fires; as the perception of \method, each is asked the two queries at every time step (\supp{E}).
As reference systems, random reminders at the median rate of the MLLMs give the level of chance; a \emph{phase prior} knows the annotated action phase under way and raises every action that can occur in it; and an \emph{oracle} knows the annotated mistakes and gives the bound the protocol allows.

\subsection{Main results}
\label{sec:when}
\paragraph{Oracle bound.}
The oracle, naming critical mistakes first, detects 85.5\% of the critical and 87.4\% of the important mistakes at 1.2 reminders per minute, with every reminder correct (\cref{tab:main}).
No system detects more than 28.9\% of the mistakes, far below this bound.

\begin{figure}[t]
\centering
\includegraphics[width=\linewidth]{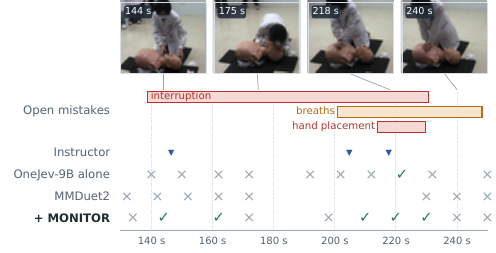}
\caption{Reminders in one coached session (camera~1, 130--250\,s) against its open mistakes (critical in red, important in amber) and the instructor's corrections (blue); \checkmark\ correct, $\times$ false. \method\ uses the same OneJev-9B answers. More in \supp{G}.}
\label{fig:qual}
\end{figure}

\paragraph{MLLMs alone.}
On their own (\cref{tab:main}, left), the MLLMs each issue 683--3{,}488 reminders, of which only 20--135 name an open mistake.
None exceeds 4.9\% precision or 14.8\% recall, compared with 4.3\% and 11.7\% for random reminders issued at the MLLMs' median rate.
The phase prior, knowing only the current phase, is more precise than every one of them (5.1\% vs.\ at most 4.9\%) and detects nearly as much as the best (14.2\% vs.\ 14.8\%).
The answers act as a prior over what tends to go wrong in the recognized step, not as evidence of its execution.

\paragraph{Streaming video LLMs.}
The ten streaming video LLMs were trained to respond when the video offers something new, such as an event, a step, or the answer to a question; a mistake in CPR is the opposite, a deviation from a standard that often persists through thirty identical compressions.
Their triggers fail in both directions, as VideoLLM-online (77 reminders, 9 of them correct) and Dispider (firing at 1\% of the time steps) stay nearly silent, while MMDuet fires at 60\% of them.
None of the ten detects more than 93 of the \nEpisodes\ mistakes.
When asked the correction query at every time step instead, nine of the ten detect more mistakes than with their own trigger, up to 178; the trigger is thus the bottleneck.

\paragraph{MLLMs with \method.}
With the same answers as its perception, \method\ (\cref{tab:main}, right) is more precise than the MLLM it queries for every one of the twelve (9.8--15.4\% vs.\ 2.9--4.9\%) and three times as precise at the median (12.1\% vs.\ 4.1\%).
Its scores also rank the open mistakes better, as AP rises for every one of the twelve in both tiers, at the median from 1.76\% to 7.87\% on the critical and from 1.46\% to 2.56\% on the important mistakes.
These medians exceed the AP of every MLLM alone, every streaming video LLM, and the phase prior (at most 2.92\% and 2.47\%).
Recall rises for all twelve in both tiers.
At the median, it doubles on the critical mistakes, which are named first (29.9\% vs.\ 13.9\%), and triples on the important ones (19.8\% vs.\ 6.6\%), nearly three quarters of which concern the breaths and their ratio to the compressions.
With \method, the ten streaming video LLMs likewise detect 95--246 mistakes instead of 6--93, each at higher precision and AP in both tiers.

The gain concentrates where compliance can be measured or tracked.
Summed over the twelve models, \method\ detects 1{,}250 instead of 125 interruptions, 640 instead of 112 ventilation mistakes, and 311 instead of 172 hand-placement mistakes.
In the session of \cref{fig:qual}, the MLLM alone names checks done minutes earlier, while \method, on the same answers, names the interruption before the instructor does and then the faulty breaths.

Under \method, the MLLMs converge.
Their recall spans a factor of less than two instead of more than seven (20.1--28.9\% vs.\ 2.0--14.8\%), and their median exceeds the privileged phase prior on every measure.
What separates them is step recognition, not size.
OneJev serves as well at 4B as at 9B and 27B (27.2--27.9\%), and the four lowest in recall are among the five worst in step recognition.

\paragraph{Comparison with the instructor.}
In the \nSessionsTrain\ coached sessions, the instructor gave \nCorrTrain\ corrections, one every two minutes, and named 21 of their \nEpisodesTrain\ scored mistakes while they were open.
In these sessions, OneJev-9B + \method\ detects 43, twice as many; the MLLM alone detects three.

\paragraph{Results by source.}
In real emergencies, \method\ triples the precision (6.7\% vs.\ 2.2\%) and detects important mistakes where the model alone detects none (16.0\% vs.\ 0.0\%), and the gain holds in every source (\supp{E}).

\subsection{Perception analysis}
\label{sec:sees}
\paragraph{Steps versus execution.}
MLLMs recognize steps, not their execution.
Step predicates separate the time steps of their annotated phase from the others, with a median AUROC per model of 0.54--0.89, above 0.8 for seven models.
Within compressions, the answers are near chance at the median, with AUROC 0.38--0.56 (median 0.47) for wrong hand placement, 0.35--0.71 (0.54) for incomplete recoil, and 0.43--0.66 (0.53) for insufficient depth.
\method's depth score reaches 0.64--0.75.
A step changes the scene for seconds; a compression's execution does not.

\paragraph{Compression rate.}
No model detects the compression runs whose rate is out of range.
Over \nRuns\ runs, the AUROC is 0.39--0.50 for the MLLMs and 0.45--0.52 for the streaming video LLMs and the phase prior, near or below chance even with more frames (\supp{F}).
The rate measured from optical flow errs by \rateErr\ compressions per minute at the median and flags runs out of range with an AUROC of \rateAUC; in \method, the rate channel reaches 0.72--0.86 with all twelve MLLMs, compared with at most 0.50 alone.

\begin{table}[t]
\centering\footnotesize
\setlength{\tabcolsep}{2.7pt}
\caption{Ablation on OneJev-9B. Det.\ counts detected mistakes; other columns as in \cref{tab:main}. AP can be positive at zero recall.}
\label{tab:ablation}
\begin{tabular}{@{}lcccccc@{}}
\toprule
Variant & Det.$\uparrow$ & R\textsubscript{crit}$\uparrow$ & R\textsubscript{imp}$\uparrow$ & Prec.$\uparrow$ & AP\textsubscript{crit}$\uparrow$ & AP\textsubscript{imp}$\uparrow$ \\
\midrule
OneJev-9B alone & 93 & 13.9 & 5.2 & 4.1 & 1.15 & 1.46 \\
\cellcolor{oursbg}OneJev-9B + \method & \cellcolor{oursbg}239 & \cellcolor{oursbg}30.3 & \cellcolor{oursbg}22.7 & \cellcolor{oursbg}13.4 & \cellcolor{oursbg}9.82 & \cellcolor{oursbg}2.95 \\
\midrule
\multicolumn{7}{l}{\textit{Component removed}} \\
\text{w/o} interval semantics & 257 & 34.1 & 21.8 & 11.7 & 8.72 & 2.68 \\
\text{w/o} procedure state & 244 & 33.4 & 19.0 & 10.6 & 7.35 & 2.81 \\
\text{w/o} severity order & 239 & 28.8 & 25.2 & 12.8 & 9.82 & 2.95 \\
\midrule
\multicolumn{7}{l}{\textit{Perception given to \method}} \\
\quad none (constants) & 47 & 0.0 & 14.4 & 6.9 & 10.99 & 2.03 \\
\text{w/} step query only & 146 & 18.3 & 14.1 & 22.8 & 10.63 & 2.50 \\
\text{w/} correction query only & 108 & 8.8 & 18.4 & 9.8 & 6.29 & 2.67 \\
\text{w/} both, shuffled in time & 201 & 26.4 & 17.5 & 11.7 & 7.88 & 2.03 \\
\midrule
\multicolumn{7}{l}{\textit{Program removed (OneJev-9B alone, measurements in its prompt)}} \\
\quad measurements as text & 95 & 12.7 & 8.0 & 4.1 & 1.60 & 1.57 \\
\bottomrule
\end{tabular}
\vspace{-2mm}
\end{table}

\subsection{Ablation study}
\label{sec:ablation}
Without interval semantics (\cref{tab:ablation}), an uncertain answer weighs as much as a confident one, so \method\ detects 18 more mistakes (257 vs.\ 239) but loses precision (11.7\% vs.\ 13.4\%) and AP in both tiers.
Without the procedure state, steps the model sees fleetingly trigger deadlines, which raises critical recall to 33.4\% but lowers precision to 10.6\%.
Without the severity order, the strongest evidence is spoken first, which raises recall on the important mistakes to 25.2\% and lowers it on the critical ones to 28.8\%.
When every answer is replaced by a constant, the program runs on the measured motion and the rescuer's speech alone and detects 47 mistakes, none of them critical, because every critical program needs a perceptual predicate, which an uninformative answer leaves undecided.
The two queries divide the work, as the step query alone recovers three fifths of the critical recall, and the correction query alone recovers four fifths of the recall on the important mistakes.
Shuffling their answers in time loses 38 of the 239 detections.
Without the program, the measurements and the guidelines' numeric targets are added to the prompt of the correction query.
The MLLM now flags the rate (AUROC 0.76 vs.\ 0.39) but detects hardly more mistakes (95 vs.\ 93) at the same precision (4.1\%).
Measurements thus help only inside the program, which detects two and a half times as many mistakes at three times the precision from the same answers.

\section{Conclusion}
\label{sec:conclusion}

\ds\ scores when an assistant should speak and what it should say, accepting a reminder only while its mistake is visible, unfixed, and correctable.
Current models, even those built to decide when to speak, lack a standard to decide against; \method\ supplies it and is more precise than every MLLM it queries, three times as precise at the median.
What remains is perception, because a model recognizes the current step but not how it is executed.
Seven in ten critical mistakes thus still go undetected; closing this gap would let a model stand in for an instructor, and \ds\ measures progress.

\paragraph{Limitations.}
\ds\ covers adult basic life support.
Pediatric and advanced life support and other guideline-governed procedures are natural extensions.

\section*{Acknowledgments}
We thank Mianyang Hospital of TCM and Guangdong Medical University, where the hospital recordings of \ds\ were collected, and the instructors, physicians, and course participants who took part in them.
The project is funded by the Deutsche Forschungsgemeinschaft (DFG, German Research Foundation) -- SFB1574 -- 471687386. This work was supported in part by the SmartAge project sponsored by the Carl Zeiss Stiftung (P2019-01-003; 2021--2026). The authors gratefully acknowledge the computing time provided on the high-performance computer HoreKa by the National High-Performance Computing Center at KIT (NHR@KIT). This center is jointly supported by the Federal Ministry of Education and Research and the Ministry of Science, Research and the Arts of Baden-W{\"u}rttemberg, as part of the National High-Performance Computing (NHR) joint funding program (\url{https://www.nhr-verein.de/en/our-partners}). HoreKa is partly funded by the German Research Foundation (DFG).

{\small
\bibliographystyle{ieeenat_fullname}
\bibliography{main}
}

\clearpage
\maketitlesupplementary
\appendix
\setcounter{table}{0}
\setcounter{figure}{0}
\renewcommand{\thetable}{S\arabic{table}}
\renewcommand{\thefigure}{S\arabic{figure}}
\renewcommand{\theHtable}{S\arabic{table}}
\renewcommand{\theHfigure}{S\arabic{figure}}
\section{Data collection and annotation}
\label{sec:datasupp}

\begin{table}[t]
\centering\footnotesize
\setlength{\tabcolsep}{3pt}
\caption{Statistics of \ds. Rec.: recordings; Views: cameras per recording; hours count every stream; Events: mistake events; Live corr.: spoken corrections localized as mistake events, \nCorrTrain\ of them in the training sessions.}
\label{tab:stats}
\resizebox{\linewidth}{!}{%
\begin{tabular}{lrrrrrrr}
\toprule
Source & Rec. & Views & Streams & Hours & Rescuers & Events & Live corr. \\
\midrule
Hospital courses & \nSessions & 1--2 & \nHospitalStreams & \hHospitalStreams & \nParticipants & \nEventsOwn & \nCorrAll \\
Ego-Exo4D CPR & \nTakes & 2 & 150 & \hEgoStreams & \nTakePeople & \nEventsEgo & -- \\
Public video & \nWild & 1 & \nWild & 2.2 & -- & \nEventsWild & -- \\
\midrule
Total & \nRecordings & 1--2 & \nStreams & \hTotal & -- & \nEventsAll & \nCorrAll \\
\bottomrule
\end{tabular}}
\end{table}

Seven annotators and four physicians took part in the annotation of \ds.

\paragraph{Public video.}
The candidates come from a main list of 2{,}224 videos from Bilibili (1{,}373), YouTube (725), news and institution sites (101), Vimeo (16), and Dailymotion (9), and from a supplementary multilingual search that added 242 videos.
Screening retained \nWebKept; the \nWild\ benchmark segments (\hWild\ hours) come from \nWebSources\ source videos by 65 uploaders, on YouTube (44), Bilibili (32), and news sites (2).
Their spoken language, identified automatically, is most often English (76 segments), Chinese (30), Spanish (23), Portuguese and German (16 each), French (12), and Russian (8).

\paragraph{Expert judgment.}
Two physicians commented on the \nSessionsFull\ complete executions and on 44 Ego-Exo4D takes in our tool and completed its score sheet; for the other \nTakesCommented\ takes, Ego-Exo4D releases the commentary of its experts (1{,}137 comments by five experts). A physician commented on the public segments in the same tool.
The tool plays both cameras of a recording from the start and records the physician's voice.
The physician corrects the rescuer as in live teaching, may pause, and restarts a recording if interrupted; speech other than Chinese is shown with machine-translated subtitles.
After the recording, the tool presents the hospital score sheet, in which the physician marks the deductions, and offers an optional spoken note.

\paragraph{Event timestamps.}
For an execution mistake, the timestamp is the first frame showing the incorrect execution; for an omitted step, the frame at which the rescuer begins the next step instead; and for a pause, the moment it exceeds its limit.

\paragraph{Speech.}
The audio of each course session is extracted at 16\,kHz and transcribed by three recognizers, namely Qwen3-ASR~\cite{qwen3asr} with a CPR context and character timestamps from its forced aligner, Paraformer~\cite{paraformer} with the score-sheet terms as hotwords, and Whisper~\cite{whisper}.
The transcript of Qwen3-ASR is the primary text.
Speakers are separated per session by pyannote~\cite{pyannote}, and their embeddings are clustered across sessions.
A cluster present in the sessions of many rescuers is the instructor, and one that occurs only in a rescuer's own sessions is that rescuer.
A language model (Qwen3-32B~\cite{qwen3}, run locally with greedy decoding) reads the whole transcript of a session, corrects misrecognized medical terms in every utterance, confirms or changes its speaker, and labels each utterance of an instructor with its purpose (correction, instruction, confirmation, explanation, or other), the score-sheet item it refers to, and a short description of the error it corrects.
The onset of each utterance is re-aligned using the corrected text and checked against the onset of the speech-band energy.
Consecutive utterances with the same purpose on the same item, at most 10\,s apart, form a candidate.
An annotator first decides whether the instructor spoke because the rescuer did something wrong, left a step out, or got stuck, or whether the utterance set the task or gave a routine command, and only for a correction marks in each camera the earliest moment the mistake can be recognized and whether and when the rescuer fixed it.
Annotators judged all 258 utterances of the instructor in this way, a second annotator re-checked every judgment and aligned the utterance boundaries with the audio, and the utterances judged not to point out a mistake were checked once more; the corrections form the \nCorrAll\ mistake events of spoken corrections (\cref{tab:stats}).
The physicians' commentary is transcribed by Whisper large-v3 on the voiced regions found by an energy detector and structured by the same language model and prompts.

\section{Action phases}
\label{sec:phases}

\Cref{tab:phases} lists the \nPhases\ action phases and the background class.
Phases are annotated in camera~1 by placing the onset frame of each phase; a phase lasts until the next onset.
The phase sequence gives the step context of every mistake event and the end of every correctable interval.

\begin{table}[t]
\centering\footnotesize
\caption{Action phases of the rescuer. Each phase starts at the frame on which its onset condition is first visible; the sequence is annotated on the first camera.}
\label{tab:phases}
\resizebox{\linewidth}{!}{%
\begin{tabular}{cll}
\toprule
Code & Phase & Onset \\
\midrule
A & Scene assessment & looks around or states that the scene is safe \\
B & Responsiveness check & first tap on the shoulders or call near the ear \\
C & Call for help & calls out or delegates the emergency call and the defibrillator \\
D & Breathing or pulse check & gaze turns to the chest or fingers reach the neck \\
E & Cervical spine assessment & hand examines the neck or the step is stated \\
F & Positioning and exposure & starts moving the patient, removes the pillow or opens clothing \\
G & Chest compressions & first downstroke \\
H & Clearing the mouth & fingers reach the mouth or remove dentures \\
I & Opening the airway & one hand on the forehead, the other lifts the chin \\
J & Rescue breaths & mouth or barrier device meets the patient's mouth \\
K & Defibrillator preparation & hand turns the device on or selects the energy \\
L & Pad placement & pads or paddles touch the chest \\
M & Clear and shock & signals or states that everyone is clear \\
N & Reassessment & compressions stop and attention turns to breathing, pulse or rhythm \\
O & Post-resuscitation care & recovery position or tidying up begins \\
X & Background & talking to the examiner, waiting, preparing equipment \\
\bottomrule
\end{tabular}}
\end{table}

\section{Comparison with existing benchmarks}
\label{sec:compare}
\begin{table*}[t]
\centering\footnotesize
\setlength{\tabcolsep}{4pt}
\caption{\ds\ next to benchmarks of procedural mistakes and of resuscitation. Views: cameras per recording; Timed feedback: corrections recorded with their time; Standard as input: the mistakes are defined by a standard given at test time; Online task: decisions are scored while the video runs. Blank: no.}
\label{tab:compare}
\resizebox{\textwidth}{!}{%
\begin{tabular}{llclcclcc}
\toprule
Benchmark & Domain & Views & Mistakes labeled by & Timed feedback & Standard as input & Patient & Real emergencies & Online task \\
\midrule
\multicolumn{9}{l}{\textit{Procedural mistakes}} \\
Assembly101 \cite{assembly101} & toy assembly & 12 & annotators &  &  & -- &  & \\
HoloAssist \cite{holoassist} & object manipulation & 1 & annotators & \cmark &  & -- &  & \cmark \\
CaptainCook4D \cite{captaincook4d} & cooking & 1 & script &  &  & -- &  & \\
IMPACT \cite{impact} & industrial assembly & 5 & annotators &  &  & -- &  & \cmark \\
QEVD \cite{qevd} & fitness & 1 & experts & \cmark &  & -- &  & \cmark \\
Ego-MC-Bench \cite{egomcbench} & cooking & 1 & instructor & \cmark &  & -- &  & \cmark \\
GuideMe \cite{guideme} & cooking, daily tasks & 1 & annotators & \cmark &  & -- &  & \cmark \\
\midrule
\multicolumn{9}{l}{\textit{Resuscitation and clinical skills}} \\
CPR-Coach \cite{cprcoach} & chest compressions & 4 & script &  &  & manikin &  & \\
EgoEMS \cite{egoems} & emergency medicine & 1 & experts &  &  & manikin &  & \\
SiMing-Bench \cite{simingbench} & resuscitation exams & 1 & experts &  & \cmark & manikin &  & \\
\midrule
\rowcolor{oursbg}\ds\ (ours) & CPR, full protocol & 1--2 & instructor, annotators, physicians & \cmark & \cmark & manikin, human & \cmark & \cmark \\
\bottomrule
\end{tabular}}
\end{table*}

\Cref{tab:compare} places \ds\ next to benchmarks for procedural mistakes and for resuscitation.

\section{The compiled rubric}
\label{sec:rubrictable}

\Cref{tab:items} lists the \nItems\ items of the hospital score sheet with their severity, scope, evidence, correctable-interval code, and standard membership.
The severity is the class of recommendation of the 2025 AHA guidelines~\cite{aha2025part7}.
Class~1 is critical, class~2a is important, and an item the guidelines do not grade is formal.
An interruption of compressions is thus critical, since pauses before and after a shock ``should be as short as possible'' and a pulse check may take ``no more than 10\,s'', both class~1~\cite{aha2025part7}, and compressions must resume within 10\,s after the breaths~\cite{aha2025bls,aha2025hs}.
The delivery of the shock, the class-1 treatment of a shockable rhythm~\cite{aha2025part9}, is critical as well; both are required steps of the provider skills test~\cite{aha2025bls}.

\begin{table*}[t]
\centering\footnotesize
\setlength{\tabcolsep}{3pt}
\caption{The compiled rubric and its membership in the hospital sheet (Hosp.), the Chinese public course (CN lay) \cite{cn2016} and the AHA provider and lay courses \cite{aha2025bls,aha2025hs}; the 19 items common to all four form the consensus standard. Until, the end of the correctable interval: P, end of the current step; C, end of the compression cycle; R, resumption of compressions; S, onset of the shock.}
\label{tab:items}
\resizebox{\textwidth}{!}{%
\begin{tabular}{rllllccccc}
\toprule
\# & Item & Severity & Scope & Evidence & Until & Hosp. & CN lay & AHA HCP & AHA lay \\
\midrule
\multicolumn{10}{l}{\textit{Assessment}} \\
1 & Scene safety & formal & deadline & speech & P & \cmark & \cmark & \cmark & \cmark \\
2 & Check responsiveness & critical & deadline & speech, vision & P & \cmark & \cmark & \cmark & \cmark \\
3 & Call for help, EMS, AED & critical & deadline & speech & P & \cmark & \cmark & \cmark & \cmark \\
4 & Check breathing & critical & deadline & vision & P & \cmark & \cmark & \cmark & \cmark \\
5 & Carotid pulse check & critical & deadline & vision & P & \cmark & & \cmark & \\
6 & Assessment within 5--10 s & critical & event & memory & P & \cmark & \cmark & & \\
7 & Cervical spine assessment & formal & deadline & vision & P & \cmark & & & \\
8 & Supine on a firm surface, no pillow & important & deadline & vision & P & \cmark & \cmark & \cmark & \cmark \\
9 & Expose the chest & formal & deadline & vision & P & \cmark & \cmark & \cmark & \cmark \\
\midrule
\multicolumn{10}{l}{\textit{Chest compressions}} \\
10 & Compression site (center of chest) & critical & persistent & geometry & C & \cmark & \cmark & \cmark & \cmark \\
11 & Hand technique (heel, interlocked, fingers off chest) & formal & persistent & vision & C & \cmark & \cmark & & \\
12 & Straight arms, vertical compression & formal & persistent & geometry & C & \cmark & \cmark & & \\
13 & Rate 100--120 per min & important & persistent & rhythm & C & \cmark & \cmark & \cmark & \cmark \\
14 & Depth 5--6 cm & critical & persistent & vision & C & \cmark & \cmark & \cmark & \cmark \\
15 & Full recoil & important & persistent & rhythm & C & \cmark & \cmark & \cmark & \cmark \\
16 & Watch the face during compressions & formal & persistent & vision & C & \cmark & & & \\
17 & Compression interruption & critical & event & rhythm & R & \cmark & \cmark & \cmark & \cmark \\
\midrule
\multicolumn{10}{l}{\textit{Airway and ventilation}} \\
18 & Clear the mouth & formal & deadline & vision & P & \cmark & & & \\
19 & Head tilt, chin lift & critical & deadline & vision & P & \cmark & \cmark & & \\
20 & Rescue breaths, ventilation volume & important & event & vision & P & \cmark & \cmark & \cmark & \cmark \\
21 & Ratio 30:2 & important & event & rhythm, memory & P & \cmark & \cmark & \cmark & \cmark \\
\midrule
\multicolumn{10}{l}{\textit{Defibrillation}} \\
22 & Defibrillator preparation, energy & formal & deadline & vision & S & \cmark & & & \\
23 & Pad position, conductive gel & important & event & vision & S & \cmark & \cmark & \cmark & \cmark \\
24 & Charging & formal & deadline & vision & S & \cmark & & & \\
25 & Clear the patient before the shock & formal & deadline & speech & S & \cmark & \cmark & \cmark & \cmark \\
26 & Shock delivery & critical & event & vision & P & \cmark & \cmark & \cmark & \cmark \\
27 & Resume compressions after the shock & important & deadline & rhythm, memory & R & \cmark & \cmark & \cmark & \cmark \\
\midrule
\multicolumn{10}{l}{\textit{After resuscitation}} \\
28 & Reassessment & formal & event & vision & P & \cmark & \cmark & \cmark & \cmark \\
29 & Post-resuscitation care & formal & event & vision & P & \cmark & \cmark & & \\
30 & Overall sequence & critical & event & memory & P & \cmark & \cmark & \cmark & \cmark \\
\midrule
\multicolumn{6}{l}{Items per standard} & 30 & 24 & 20 & 19 \\
\bottomrule
\end{tabular}}
\end{table*}

\section{Evaluation details}
\label{sec:intervals}

\paragraph{Correctable intervals.}
The end $c_e$ of the correctable interval of a mistake with visibility onset $v_e$ is computed from the phase sequence of its recording, following the \emph{Until} column of \cref{tab:items}.
Compression cycles are the maximal spans of phase G, the annotated compressions of one cycle.
For code C, $c_e$ is the end of the cycle that contains $v_e$, or the start of the next cycle if $v_e$ lies between cycles; for code R, the start of the first cycle after $v_e$; for code S, the onset of the first phase M after $v_e$; for code P, the end of the first phase other than background whose onset is not earlier than 2\,s before $v_e$, the tolerance of the phase boundaries.
If the recording ends first, $c_e$ is the end of the recording.
Where the annotation records that the rescuer fixed the mistake, the interval ends at that moment if it comes first.
Events of one action within one compression cycle (compression actions), one phase (step actions), or one recording (omissions) count as one mistake, which is open during the interval of each of its events and not between them.

\paragraph{Timed items.}
The two pause items (17 and 27) are labeled from the phase annotation wherever it shows them.
A pause is the time between two compression phases, with the phases of all rescuers merged, or between the last compression phase and the reassessment or the post-resuscitation care; a pause of more than 10\,s is an interruption (item~17), visible from its tenth second and open until compressions resume.
Rhythm analysis and shock are excluded.
Of a pause that contains them, the part before them counts for item~17, and compressions that resume later than 10\,s after them violate item~27.
A pause is not labeled where the view is not marked as clear or where strokes were counted within it.

\paragraph{Reminders.}
Scores are read at every time step of \stepLen\,s and shifted by the system's measured latency.
An action is raised while its score exceeds the system's threshold, which is zero for the log-odds of an MLLM alone and for the lower bound of \method; a streaming video LLM uses its own trigger.
At a time step at least $W$ after its last reminder, a system names the action it ranks first among those raised and not yet named during their current raise, by score and, for \method, class~1 before class~2a; a raise is named at most once.
For the AP of a tier, the threshold is swept over the scores of the actions that contain an item of that tier, computed from the items of that tier where a system scores items; reminders are issued as above among these actions only, and a reminder is correct if it names an open mistake of that tier, while one that names an open mistake of the other tier only is not counted, so that an order of speaking between the tiers neither raises nor lowers it. AP is the area under the resulting precision--recall curve.

\paragraph{The MLLMs alone.}
What separates the models is how readily they speak.
The more often a model speaks, the more it detects (Spearman rank correlation 0.88 between rate and recall), but not more precisely ($-0.24$); the three 27B models are the most reticent (1.1--2.4 reminders per minute vs.\ 3.1--5.6).

\paragraph{The MLLMs under \method.}
Qwen3.8-27B, with the lowest recall on its own (2.0\%), reaches 25.8\% under \method.
\Cref{tab:conditions} gives the results of OneJev-9B alone and under \method\ per source and condition. The gain is largest in the hospital courses (precision 15.1\% vs.\ 2.8\%, recall 37.8\% vs.\ 9.8\%); on Ego-Exo4D, where the model alone is already precise (13.5\%), \method\ raises recall from 13.3\% to 16.7\%.
\begin{table}[!b]
\centering\footnotesize
\setlength{\tabcolsep}{7pt}
\caption{OneJev-9B alone and with \method\ by source and condition. Recall on all mistakes (R) and precision in \%.}
\label{tab:conditions}
\begin{tabular}{@{}lcccc@{}}
\toprule
 & \multicolumn{2}{c}{OneJev-9B alone} & \multicolumn{2}{c}{+ \method\ (ours)} \\
\cmidrule(lr){2-3}\cmidrule(l){4-5}
Source, condition & R$\uparrow$ & Prec.$\uparrow$ & R$\uparrow$ & Prec.$\uparrow$ \\
\midrule
Hospital courses & 9.8 & 2.8 & \cellcolor{oursbg}37.8 & \cellcolor{oursbg}15.1 \\
Ego-Exo4D & 13.3 & 13.5 & \cellcolor{oursbg}16.7 & \cellcolor{oursbg}14.1 \\
Public video & 7.6 & 2.3 & \cellcolor{oursbg}24.1 & \cellcolor{oursbg}8.1 \\
\quad real emergencies & 6.5 & 2.2 & \cellcolor{oursbg}15.2 & \cellcolor{oursbg}6.7 \\
\quad $\geq$\,2 rescuers & 8.0 & 2.6 & \cellcolor{oursbg}26.5 & \cellcolor{oursbg}8.8 \\
\bottomrule
\end{tabular}
\end{table}

Without any annotation, \method\ exceeds the privileged phase prior on every measure at the median, namely precision (12.1\% vs.\ 5.1\%), recall on the critical (29.9\% vs.\ 14.1\%) and on the important mistakes (19.8\% vs.\ 14.4\%), and AP in both tiers (7.87\% vs.\ 2.02\% and 2.56\% vs.\ 1.46\%).

\paragraph{Streaming video LLMs.}
VideoLLM-online~\cite{videollmonline} runs with the rule of its demonstration, a response when the probability of the frame-interval token falls below 0.725, at 2\,fps.
MMDuet~\cite{mmduet} runs with the configuration of its proactive question-answering benchmark, a response when the sum of its informative and relevance scores exceeds 0.5 with earlier responses removed from the context, at 2\,fps and 400 frames of context; it takes video only, the input it was trained on.
OneStreamer~\cite{onestreamer} runs its official proactive loop, a response when the generated turn carries its response token, with a sliding context of 64 frames.
Dispider~\cite{dispider} runs its official streaming loop over windows of 16\,s and speaks when the logit of its decision model is positive, its default; it takes one question per stream, so the rescuer's speech of the last 12\,s is appended to the question at each decision.
Streamo~\cite{streamo} runs its official loop of three states (silence, standby, response) at 1\,fps, the rate it was trained at, with its sliding window of 300 rounds, and speaks when a turn opens with its response token.
ThinkStream~\cite{thinkstream} writes a short thought after every second of video, with its official sampling and thinking budget of 20 tokens and a context of the last 20\,s of video and all text, and speaks when the thought is followed by its response token.
Proact-VL~\cite{proactvl}, in its variant on Qwen3-VL, speaks when its response head exceeds 0.3, the threshold of its evaluation, under its prompt for real-world guidance.
LiveStar~\cite{livestar} runs its streaming decoding and responds when its last response, scored as the answer to the new frame, is less likely than on its own frame by more than its default factor of 1.06 in perplexity.
MMDuet2~\cite{mmduet2} runs the loop of its official client, in which the stream is a chat whose turns hold the new frames and the model responds unless it writes its silence string, \emph{NO REPLY}; its context is restarted every 180\,s, the length of the videos it was trained and evaluated on.
ProAssist~\cite{proassist}, in its variant conditioned on task knowledge with a context of 4096 tokens, which it frees by summarizing the dialog so far, runs its streaming loop at 2\,fps with the instruction as its task knowledge, and speaks at a frame when the probability of its end-of-turn token is at most 0.3, the threshold of its streaming example.
Streamo, ThinkStream, Proact-VL, ProAssist, and MMDuet2 receive each utterance of the rescuer as text in the turn of the second in which it ends, as they receive a user's words while the video runs; LiveStar, whose loop takes no text while the video runs, receives the speech of the last 12\,s with its instruction, as Dispider does.
On the example videos released with them, the streaming models reproduce the behavior their authors document.
VideoLLM-online narrates its cooking demonstration (\emph{you stir the mixture in the pot}) at 29 of 52 time steps, MMDuet answers the questions of its office and driving examples at about one frame in ten, OneStreamer answers its example question once the evidence appears, Streamo narrates each step of its cooking example as it ends, Proact-VL comments on its game example second by second, LiveStar narrates the events of its two examples in their annotated order, ProAssist gives the documented replies of its streaming example at the same 36 of 67 frames, MMDuet2 reports the announcements of its game example in the documented order, and ThinkStream responds each time the person in its example shows an object to the camera, as asked.
The median latency of one decision, measured on NVIDIA A100 GPUs with 40\,GB of memory, is 0.2 to 0.8\,s for the MLLMs alone, 0.3 to 1.7\,s for \method, and 0.2 to 1.8\,s for the streaming video LLMs with their own rule, all below the time step of \stepLen\,s, except for MMDuet2, whose context of up to 360 frames takes 2.4\,s per decision; every reminder is scored at the time its system finishes the decision. The latency of Dispider was not measured, and it is scored without delay, which can only favor it.

\paragraph{Streaming video LLMs as the perception of \method.}
To serve as the perception of \method, each streaming model is asked the two questions of the MLLMs at every time step, on the same 4-s clip at 2\,fps with the rescuer's speech as text, and the log-odds of each option against \emph{nothing is wrong} (or \emph{none of these}) are read at the first position of the answer, without generation; its own decision rule is not used.
OneStreamer and LiveStar receive the clip as the MLLMs do; MMDuet2 receives the clip as one video in the chat template of its checkpoint, its format for offline video; Streamo, ThinkStream, and Proact-VL receive it laid out as the one-second turns of their streaming format, the earlier turns closed by their silence output.
\Cref{tab:stream3} compares, for every streaming model, its own trigger, its answers to the correction query at every time step, read by the rule of the MLLMs alone, and the same model as the perception of \method.
Read by \method, their recall is 10.9--28.2\% (0.7--10.7\% with their own trigger, and 20.1--28.9\% for the twelve MLLMs under \method); every one of them is more precise than when answering the correction query alone (6.5--16.5\% vs.\ 2.5--6.7\%) and ranks the mistakes of both tiers better than with its own trigger (AP 6.21\% vs.\ 0.24\% on the critical and 2.20\% vs.\ 0.29\% on the important mistakes at the median).
\begin{table*}[t]
\centering\footnotesize
\setlength{\tabcolsep}{4pt}
\caption{Streaming video LLMs under three decision rules: their own trigger; the correction query of the MLLMs at every time step, with a reminder when the log-odds of an action against silence is positive; and the same model as the perception of \method. Detected: mistakes detected of \nEpisodes; precision and AP in \%.}
\label{tab:stream3}
\begin{tabular}{lcccccccccccc}
\toprule
 & \multicolumn{4}{c}{Own trigger} & \multicolumn{4}{c}{Correction query at every step} & \multicolumn{4}{c}{+ \method\ (ours)} \\
\cmidrule(lr){2-5}\cmidrule(lr){6-9}\cmidrule(lr){10-13}
Model & Detected & Prec.$\uparrow$ & AP\textsubscript{crit}$\uparrow$ & AP\textsubscript{imp}$\uparrow$ & Detected & Prec.$\uparrow$ & AP\textsubscript{crit}$\uparrow$ & AP\textsubscript{imp}$\uparrow$ & Detected & Prec.$\uparrow$ & AP\textsubscript{crit}$\uparrow$ & AP\textsubscript{imp}$\uparrow$ \\
\midrule
VideoLLM-online \cite{videollmonline} & 6 & 11.7 & 0.12 & 0.29 & 3 & 2.5 & 3.77 & 1.22 & \cellcolor{oursbg}162 & \cellcolor{oursbg}12.3 & \cellcolor{oursbg}5.40 & \cellcolor{oursbg}2.18 \\
MMDuet \cite{mmduet} & 65 & 2.7 & 1.17 & 0.29 & 171 & 5.7 & 3.00 & 1.40 & \cellcolor{oursbg}227 & \cellcolor{oursbg}13.7 & \cellcolor{oursbg}6.02 & \cellcolor{oursbg}2.06 \\
Dispider \cite{dispider} & 10 & 4.8 & 0.12 & 0.02 & 138 & 5.4 & 3.07 & 1.11 & \cellcolor{oursbg}188 & \cellcolor{oursbg}13.6 & \cellcolor{oursbg}6.41 & \cellcolor{oursbg}2.56 \\
ProAssist \cite{proassist} & 82 & 11.0 & 2.21 & 0.41 & 165 & 6.7 & 2.91 & 0.95 & \cellcolor{oursbg}207 & \cellcolor{oursbg}16.5 & \cellcolor{oursbg}5.89 & \cellcolor{oursbg}2.22 \\
LiveStar \cite{livestar} & 9 & 1.6 & 0.04 & 0.02 & 139 & 4.5 & 2.39 & 0.99 & \cellcolor{oursbg}95 & \cellcolor{oursbg}6.5 & \cellcolor{oursbg}2.79 & \cellcolor{oursbg}2.34 \\
MMDuet2 \cite{mmduet2} & 38 & 3.2 & 0.34 & 0.38 & 176 & 5.8 & 2.13 & 0.89 & \cellcolor{oursbg}197 & \cellcolor{oursbg}11.4 & \cellcolor{oursbg}5.14 & \cellcolor{oursbg}1.92 \\
Streamo \cite{streamo} & 93 & 7.8 & 2.05 & 0.44 & 178 & 6.1 & 2.18 & 1.32 & \cellcolor{oursbg}218 & \cellcolor{oursbg}16.3 & \cellcolor{oursbg}11.09 & \cellcolor{oursbg}2.02 \\
ThinkStream \cite{thinkstream} & 66 & 4.7 & 0.79 & 0.50 & 128 & 4.1 & 1.59 & 0.55 & \cellcolor{oursbg}185 & \cellcolor{oursbg}15.1 & \cellcolor{oursbg}10.79 & \cellcolor{oursbg}1.69 \\
Proact-VL \cite{proactvl} & 17 & 3.3 & 0.15 & 0.06 & 80 & 4.9 & 1.46 & 2.35 & \cellcolor{oursbg}246 & \cellcolor{oursbg}11.9 & \cellcolor{oursbg}12.29 & \cellcolor{oursbg}2.35 \\
OneStreamer \cite{onestreamer} & 15 & 2.3 & 0.08 & 0.23 & 42 & 5.1 & 1.39 & 0.71 & \cellcolor{oursbg}238 & \cellcolor{oursbg}13.0 & \cellcolor{oursbg}11.44 & \cellcolor{oursbg}2.21 \\
\bottomrule
\end{tabular}
\end{table*}

VideoLLM-online, MMDuet, Dispider, and ProAssist receive the prompt in the chat format of their training data and the frames encoded as in their streaming loops; Dispider receives every frame twice, as it takes 16 frames per clip.

\paragraph{Privileged references.}
The phase prior raises every action during each annotated phase in which it can occur.
The oracle reads the annotated mistakes and chooses, per stream, its reminders by an integer program over all schedules the protocol allows.
A reminder names an action at a time step at which a mistake of it is open, counts for every open mistake of that action, and is followed by $W$ of silence; the program maximizes the critical mistakes named, then all mistakes named, then minimizes the reminders.
Its reminders are scored like those of any system; the mistakes it misses are open only between two time steps (6.7\%) or fall into the silence after another reminder (7.1\%). Deciding at every frame of the 2-fps input instead of every \stepLen\,s would raise this bound only to 89.9\%, so the time step barely limits a system.

\paragraph{Rate channel.}
A compression run is a sequence of at least eight counted strokes without a gap over 1.5\,s, an annotated occlusion not counting as a gap; its rate is out of range outside 100--120 per minute.
A system's score for a run is the highest score it gives the rate action at the time steps of the run; a run on which it gives none counts as not flagged.

\section{\method\ details}
\label{sec:methoddetails}

\paragraph{Inputs.}
\method\ reads the same camera and the same speech as every system of the benchmark, in three ways.
The MLLM answers two multiple-choice queries per time step over the last \winLen\,s at 2\,fps, namely which of 25 predicates holds (the steps of the procedure and properties such as straight arms), and which correction is due (the correction query of the main paper); the probability of a predicate is the sigmoid of the log-odds of its option against the option that none applies.
The compression rhythm is measured at the camera's native frame rate (below).
A person and hand detector~\cite{deimv2} on the same frames gives the share $o(t)$ of the last 4\,s in which neither a person nor a hand is found.

\paragraph{Rank normalization and procedure state.}
The rank normalization maps each probability to its mid-rank quantile among the model's answers to all predicates of the same query over the time steps of the stream observed so far, combined with the same distribution over the streams processed before at the weight $N_0$ of B{\"u}hlmann's credibility constant~\cite{buhlmann1967}.
At each decile of the earlier answers, the share of a time step's answers below it varies within a stream ($s_w^2$) and between streams ($\tau^2$, estimated as by B{\"u}hlmann and Straub~\cite{buhlmann1970}), and $N_0=\sum s_w^2/\sum\tau^2$ over the deciles; it is computed for every stream from the streams processed before, without labels.
The procedure state is a forward filter with one state per phase and a background state; transitions follow the guideline order, and the likelihood of a state rises with the normalized rank of its predicates and with measured compressions.

\paragraph{Interval arithmetic.}
With $[\ell_\phi,u_\phi]$ the interval of a formula $\phi$,
\begin{align}
\phi\wedge\psi &\mapsto [\min(\ell_\phi,\ell_\psi),\,\min(u_\phi,u_\psi)],\\
\neg\phi &\mapsto [-u_\phi,\,-\ell_\phi],\\
\mathit{once}_{[a,b]}(\phi)(t) &\mapsto \textstyle\max_{t-b\le t'\le t-a}\,[\ell_\phi(t'),u_\phi(t')],\\
\mathit{first}(\phi)(t) &\mapsto \phi(t)\wedge\neg\,\mathit{once}(\phi)(t-1),
\end{align}
the maximum taken per bound and disjunction dual to conjunction; $\mathit{within}(\phi,\psi,T)$ is $\mathit{once}_{[0,T]}(\psi)$ read once $\phi$ has occurred.

\paragraph{Programs.}
The programs take their quantities from the guidelines and the AHA skills checklists.
A pause of more than 10\,s is an interruption outside rhythm analysis and shock, since compressions resume within 10\,s after the breaths~\cite{aha2025bls,aha2025hs} and a pulse check takes no more than 10\,s~\cite{aha2025part7}; compressions resume immediately after a shock~\cite{aha2025bls}, which the program reads as within the same 10\,s; a cycle holds 30 compressions and the rate lies within 100--120 per minute~\cite{aha2025part7}; and breathing is checked for 5--10\,s~\cite{cn2016}.
The score of an item is its violation formula plus 0.05 times the model's judgment of the item in the correction query, which orders items that the formula ties, averaged over time steps by an exponential moving average with factor 0.5; the decision reads its lower bound.
These constants are the same for every model and stream.

\paragraph{Rhythm measurement.}
The rescuer's upper body is located from pose keypoints~\cite{rtmpose} and cropped; dense optical flow~\cite{farneback2003} between consecutive frames gives its median vertical velocity, filtered over trailing windows only, whose peaks are strokes.
The log intervals between strokes of the streams processed before and of this stream so far are split by the Otsu threshold~\cite{otsu1979}; strokes closer than the split form a run, compressions are in progress while the time since the last stroke of a run of at least three strokes is below the split, and the rate is 60 over the median interval of the current run.
\begin{figure}[!b]
\centering
\begin{subfigure}{\linewidth}\centering\includegraphics[width=\linewidth]{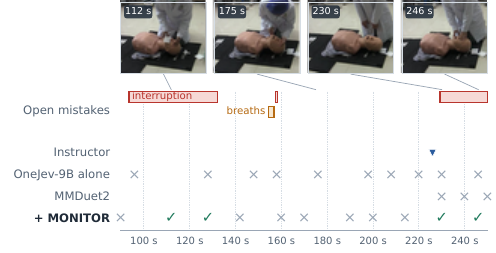}\caption{Coached session P03, 90--250\,s.}\end{subfigure}\\[3pt]
\begin{subfigure}{\linewidth}\centering\includegraphics[width=\linewidth]{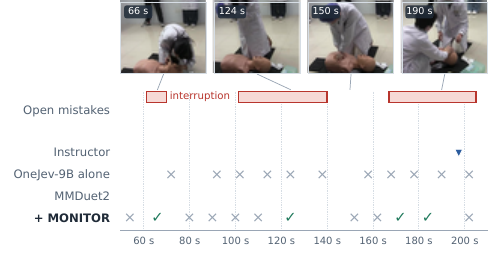}\caption{Coached session P18, 50--210\,s.}\end{subfigure}\\[3pt]
\begin{subfigure}{\linewidth}\centering\includegraphics[width=\linewidth]{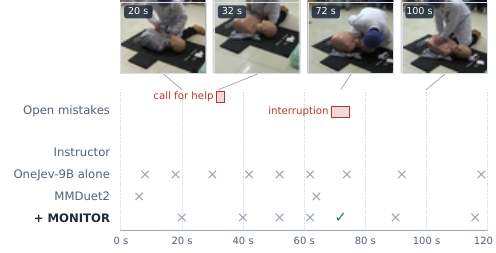}\caption{Coached session P07, 0--120\,s.}\end{subfigure}
\caption{Reminders in three more coached sessions, in the format of \cref{fig:qual} (camera~1), against their open mistakes (critical in red, important in amber) and the instructor's corrections (blue); \checkmark\ correct, $\times$ false.}
\label{fig:qualsupp}
\end{figure}

\paragraph{Frame-rate probe.}
For every compression run with verified strokes, the 4\,s that end 6\,s into the run, or at its end, were shown to OneJev-9B at 2, 4, 8 and 16\,fps and to Qwen3.8-27B at 2, 8 and 16\,fps, with the question whether the rescuer compresses outside 100--120 per minute, answered by the log-odds of \emph{yes} against \emph{no}; the area under the ROC curve is taken over the \nRuns\ runs. Both models merge two frames into one temporal patch~\cite{onejev,qwen38}, so that 16\,fps give eight temporal patches per second, above the Nyquist limit of every rate up to 240 per minute.
At 2\,fps, two compressions per second lie beyond the Nyquist limit, but more frames do not help, as the AUROC of OneJev-9B is 0.35, 0.35, 0.38 and 0.34 at 2, 4, 8 and 16\,fps, and that of Qwen3.8-27B 0.48, 0.49 and 0.49 at 2, 8 and 16\,fps.
The scores of OneJev-9B fall as the counted rate rises (Spearman rank correlation $-0.3$ at every frame rate), so the model mistakes fast compressions for correct ones.

\section{Qualitative examples}
\label{sec:qualsupp}
\Cref{fig:qualsupp} shows three more coached sessions in the format of \cref{fig:qual}, showing the evaluated camera, the open mistakes of the consensus standard, the instructor's corrections on them, and the reminders of OneJev-9B alone, MMDuet2 with its own trigger, and OneJev-9B with \method.
Over the three windows, OneJev-9B alone issues 30 reminders and MMDuet2 issues 5, none of them correct; \method\ issues 30, of which 9 are correct.
In (a) and (b), \method\ names each interruption while it is open; in (b), MMDuet2 stays silent throughout.
In (c), the rescuer begins compressions without calling for help, a mistake open for three seconds that no system names, because a step that opens the procedure has to be recognized before the procedure state is established.

\section{File formats}
\label{sec:formats}

Each recording has one event file, one phase file with onset frames and codes, one stroke file with the stroke and breath times, one score-sheet file with the verdict of every item and its source, and one speech file.
An event records the rubric item, its sources, and for each camera the evidence class and the earliest visible frame; for the hospital and public recordings it also records whether and when the mistake was fixed.
The speech file holds the rescuer's utterances with word-level timestamps, speaker roles, loudness and duration.
The rubric is one table with the columns of \cref{tab:items}; a standard is a subset of its rows, and the grouping of items into corrective actions is a second table.
Public video segments are listed by source link and time span.

\section*{Ethics and consent}
The hospital recordings were approved by the ethics committees of the two participating institutions, and every participant gave signed written informed consent to recording and to the public release of their video and speech; the frames of these recordings shown in this paper are covered by this consent.
Ego-Exo4D~\cite{egoexo4d} is used under its license and not redistributed.
For public videos, \ds\ releases only the links and our annotations; only the hospital recordings are released as video.

\section*{Societal impact}
An assistant that corrects a rescuer helps only if its corrections are warranted; a false reminder during a real resuscitation could distract the rescuer when it matters most.
\ds\ is built to measure exactly this risk, and its results show that current models are far from the reliability such use requires.
\method\ is a research system for measuring and improving timely correction, not a medical device; no system evaluated here should guide a resuscitation without clinical validation.

\end{document}